\documentclass[11pt]{article}

\usepackage[final]{acl}

\usepackage{times}
\usepackage{latexsym}
\usepackage{booktabs}       
\usepackage{multirow}       
\usepackage{amsmath}
\usepackage{amssymb}
\usepackage{amsthm}
\usepackage{natbib}

\usepackage[T1]{fontenc}

\usepackage[utf8]{inputenc}

\usepackage{microtype}

\usepackage{inconsolata}

\usepackage{graphicx}
\usepackage{multirow}
\usepackage{algorithm}
\usepackage{algpseudocode}
\usepackage{stfloats}

\title{Less Random, More Incoherent: Greedy Hadamard Alignment for LLM Quantization}

\author{Yun Ye, Zhaoqi Wu, Xueshu Wang, Cong Zhang, \\{\bf Zhonghua Sun, Yongbo Zhu, Beryl Xu}\\
  Intel China \\
  \texttt{yun.ye@intel.com} 
}

\begin{document}
\maketitle
\begin{abstract}
Hadamard preprocessing is widely used in large language model (LLM) quantization to reduce activation coherence and suppress peaks. Existing methods typically rely on random sign flips before the Hadamard transform, which do not use information from the target data distribution. We propose Greedy Hadamard Alignment (GHA), a simple training-free method to build a signed-permutation preconditioner from calibration data. GHA uses a pooled representative activation, a greedy search over flat targets, and an efficient alignment step that is analytically optimal once the target is fixed. We also study when one shared GHA preconditioner can transfer across LLM activations. GHA works best when activations are directionally aligned and stable across calibration sources. Overall, GHA improves post-quantization model quality over randomized Hadamard baselines, with the strongest gains in KV-cache quantization, more moderate gains for hidden states, and little compute overhead during inference.
\end{abstract}

\section{Introduction}

As large language models (LLMs) grow, their memory and computation costs become harder to manage. Quantization is a common way to reduce this burden while keeping the accuracy loss acceptable.

\begin{figure*}[t]
\centering
\includegraphics[width=\linewidth]{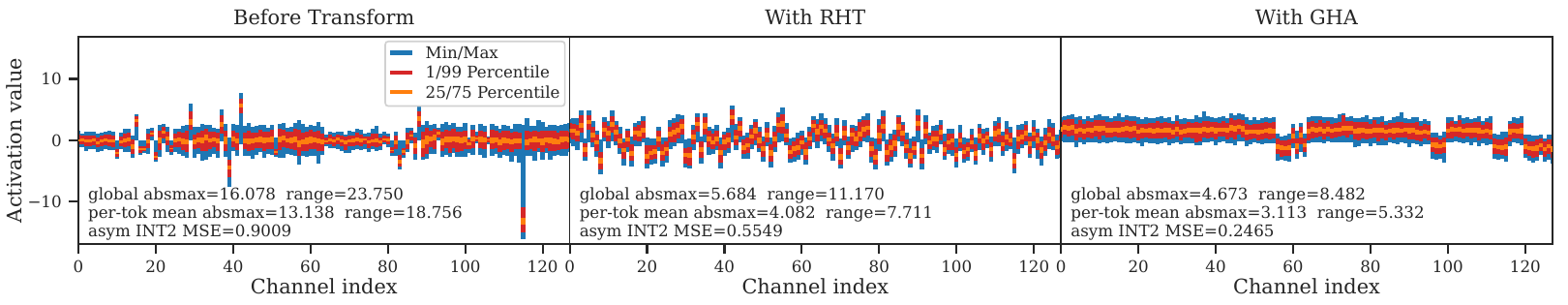}
\caption{Illustrative pre-RoPE Key distribution from Llama-2-7B (layer 5, head 0) before transform, with RHT, and with GHA (calibrated using channel-wise medians).}
\label{fig:intro-key-distribution}
\end{figure*}

One main difficulty in LLM quantization is that activations can be highly concentrated in a few coordinates, creating a small number of large outliers \citep{bondarenko-etal-2021-understanding,sun2024massive}. This concentration can be viewed as high activation coherence, which becomes more pronounced at larger model scales \citep{NEURIPS2022_c3ba4962} and makes low-bit quantization harder by enlarging the value range seen by quantizers.

Among existing solutions, Hadamard-based incoherence preprocessing has become one of the most practical choices for LLM quantization \citep{GONG2025107856,liu2025lowbitmodelquantizationdeep}. It reduces activation coherence by spreading directional concentration across dimensions, and it can be implemented efficiently by the Fast Walsh-Hadamard Transform (FWHT) \citep{1674569} without general multiplications. In practice, many methods apply a random sign matrix before the Hadamard transform to avoid unfavorable alignment with the fixed Hadamard basis \citep{10.1145/1132516.1132597,doi:10.1137/090771806}. This Randomized Hadamard Transform (RHT) is simple and often effective, but its random signs are selected independently of the target data. Therefore, standard RHT does not directly optimize the post-transform activation range for the target data.

This raises the main question of this work: can we replace random sign flips with better preconditioning before the Hadamard transform, so as to promote incoherence more effectively? Based on this idea, we propose Greedy Hadamard Alignment (GHA), a simple training-free method that constructs a signed-permutation preconditioner $DP$ from a pooled representative activation computed from calibration data so as to reduce the post-transform peak $\|HDPx\|_{\infty}$, where $H$ is a Hadamard matrix, $D$ is a diagonal sign matrix, $P$ is a permutation matrix, and $x$ denotes an activation vector. GHA requires no model training or gradient-based optimization and only uses a small calibration set. It uses a surrogate objective as an effective optimization target for reducing the post-transform peak. A key observation is that, once a flat target is fixed, the difficult signed-permutation step admits an analytical solution. By the rearrangement inequality \citep{hardy1952inequalities}, the optimal permutation is obtained by sorting and matching the magnitudes of the input and the target. GHA then only needs to search greedily over the flat target itself. We also implement $HDPx$ with a fused kernel, where the extra inference overhead of applying $DP$ over a plain Hadamard transform is nearly negligible in our benchmarks. Figure~\ref{fig:intro-key-distribution} gives an illustrative pre-RoPE Key example, where GHA produces a visibly flatter distribution than both the original tensor and a representative RHT draw.

The contributions of this paper are three-fold. First, we propose GHA, a training-free method that combines a greedy flat-target search with an analytically optimal alignment step for any fixed target. Second, we evaluate GHA across KV-cache and hidden-state quantization and show that it outperforms randomized Hadamard baselines overall, especially for KV-cache quantization. Third, we show that, with a fused implementation, GHA introduces almost no extra inference overhead.

\section{Related Work}

Work on reducing activation coherence in LLM quantization mainly falls into three groups. These are mixed-precision methods \citep{NEURIPS2022_c3ba4962}, scaling-based equivalent transformations \citep{pmlr-v202-xiao23c,wei-etal-2023-outlier,shao2024omniquant}, and orthogonal-transform methods. Our work belongs to the third group and focuses on preprocessing before the Hadamard transform.

Randomized projections and orthogonal mixing have a longer history in randomized preconditioning \citep{doi:10.1137/090767911,10.1145/1132516.1132597}. In LLM quantization, QUIP \citep{NEURIPS2023_0df38cd1} studies random orthogonal pre- and post-processing, QuIP\# \citep{pmlr-v235-tseng24a} uses the Randomized Hadamard Transform (RHT), and QuaRot \citep{NEURIPS2024_b5b93943} extends Hadamard-based rotation to end-to-end W4A4KV4 quantization. DFRot \citep{xiang2025dfrot} studies why randomized Hadamard preprocessing can outperform randomized dense orthogonal rotations in low-bit settings.

Some later works add more structure. RotateKV \citep{ijcai2025p690} adds calibrated channel reordering for KV tensors. GSR \citep{choi-etal-2025-grouped} uses grouped Walsh blocks. SpinQuant \citep{liu2025spinquant}, FlatQuant \citep{sun2025flatquant}, ButterflyQuant \citep{xu2026butterflyquantultralowbitllmquantization}, DuQuant \citep{NEURIPS2024_9febda1c}, and PeRQ \citep{sanjeet2026pushing} replace purely random rotations with learned, heuristic, or calibrated transformations.

Our work is closest to methods that keep the Hadamard structure while improving its surrounding transformations. GHA is training-free. It uses calibration data but requires no model training or gradient-based optimization. It constructs a signed-permutation preconditioner from a Hadamard-based surrogate objective, with an analytical alignment step and a lightweight greedy target search. To our knowledge, this is the first work to study signed-permutation preconditioning for Hadamard-based LLM quantization.

\section{Greedy Hadamard Alignment}

\subsection{Problem Formulation}

Let $H$ be a normalized Hadamard matrix of size $d \times d$, satisfying
\begin{equation*}
H^\top H = I, \quad H_{ij} \in \left\{ \pm \frac{1}{\sqrt{d}} \right\}.
\end{equation*}
Given an input vector $x$ with dimension $d$, let $P$ be a permutation matrix and let $D$ be a diagonal sign matrix with entries in $\{\pm 1\}$. The objective is to minimize the peak value of the transformed output: 
\begin{equation}
  \min_{P, D} \|HDPx\|_\infty.
\label{eq:original_objective}
\end{equation}
Direct optimization of this discrete combinatorial problem is difficult because the $\ell_\infty$ objective is non-smooth and many local changes do not affect the current maximum. Instead of solving this problem exactly, GHA uses a surrogate view to extract useful structure and turn it into an efficient alignment procedure.

\subsection{Flat-Target Surrogate Objective}
\label{sec:flat-target-surrogate}
If we relax the search space to arbitrary orthogonal transforms, then we have
\begin{equation*}
\min_{Q^\top Q = I} \|Qx\|_\infty = \frac{\|x\|_2}{\sqrt d}.
\end{equation*}
The minimum is attained when all coordinates of $Qx$ have equal magnitude. It suggests the following flat target set:
\begin{equation*}
\mathcal{F}_\rho
= \left\{ \pm \frac{\rho}{\sqrt d} \right\}^d,
\quad \rho = \|x\|_2.
\end{equation*}
Let $y = HDPx$. Then, for any $z \in \mathcal{F}_\rho$,
\begin{equation*}
\begin{aligned}
\|y-z\|_2
&\ge \|y-z\|_\infty \\
&\ge \|y\|_\infty - \|z\|_\infty \\
&= \|y\|_\infty - \frac{\rho}{\sqrt d}.
\end{aligned}
\end{equation*}
Therefore, the $\ell_2$ distance from $y$ to the flat target set $\mathcal{F}_\rho$ gives an upper bound on $\|y\|_\infty$:
\begin{equation*}
\|y\|_\infty \le \frac{\rho}{\sqrt d} + \min_{z \in \mathcal{F}_\rho} \|y-z\|_2.
\end{equation*} 
This motivates the following distance-based surrogate objective:
\begin{equation*}
\min_{P, D, z \in \mathcal{F}_\rho} \|HDPx - z\|_2^2.
\end{equation*}
Here $z$ is a flat target for the optimization over $P$ and $D$. Although the bound may not be tight, we find that minimizing the surrogate effectively reduces the actual post-transform peak (see Appendix~\ref{sec:appendix-surrogate-upper-bound}). Using the orthogonality of $H$, we can rewrite it as
\begin{equation*}
\min_{P, D, z \in \mathcal{F}_\rho} \|DPx - H^\top z\|_2^2.
\end{equation*}
In this pullback form, $H^\top z$ is the corresponding target in the pre-Hadamard domain.
Expanding the square gives
\begin{equation*}
\begin{aligned}
\|DPx - H^\top z\|_2^2
&= \|DPx\|_2^2 + \|H^\top z\|_2^2 \\
&\quad - 2\langle DPx, H^\top z\rangle \\
&= 2\rho^2 - 2\langle DPx, H^\top z\rangle.
\end{aligned}
\end{equation*}
Therefore, we can equivalently work with the following inner-product form of the surrogate objective:
\begin{equation*}
\max_{P,D,z \in \mathcal{F}_\rho}\langle DPx, H^\top z\rangle.
\end{equation*}

\subsection{Signed Permutation Alignment}

For fixed $z$, let $u = H^\top z$. Then the diagonal sign matrix can be optimized coordinate-wise for any permutation $P$, so the problem reduces to
\begin{equation*}
\max_{P} \sum_{i=1}^d |(Px)_i|\,|u_i|.
\end{equation*}
Since $P$ only permutes the coordinates of $x$, sorting $|Px|$ gives the same sequence as sorting $|x|$. Once $z \in \mathcal{F}_\rho$ is fixed, the remaining step is a rearrangement problem. By the rearrangement inequality, the optimum matches the entries of $|x|$ and $|u|$ in the same order. We therefore sort both vectors by magnitude, use the resulting match to build $\hat{P}$, and then choose the signs so that $\hat{D}\hat{P}x$ agrees coordinate-wise with $u$.

This reduces the fixed-target surrogate alignment problem to a deterministic sorting problem once $z$ is fixed. It does not solve Eq.~\eqref{eq:original_objective} globally. The procedure is summarized in \hyperref[alg:gha-core]{Algorithm~\ref*{alg:gha-core}}.
\begin{algorithm}
\caption{Signed Permutation Alignment}
\label{alg:gha-core}
\begin{algorithmic}[1]
\State $u \gets H^\top z$
\State $\mathrm{idx}_x \gets \operatorname{argsort}_{\downarrow}(|x|)$
\State $\mathrm{idx}_u \gets \operatorname{argsort}_{\downarrow}(|u|)$
\State $\hat{P} \gets 0 \in \{0,1\}^{d \times d}$
\For{$t \gets 1$ \textbf{to} $d$}
  \State $i_t \gets \mathrm{idx}_x[t],\quad c_t \gets \mathrm{idx}_u[t]$
  \State $\hat{P}_{c_t,i_t} \gets 1$
\EndFor
\State $v \gets \hat{P}x$, $\hat{D} \gets I_d$
\For{$i \gets 1$ \textbf{to} $d$}
  \State $\hat{D}_{i,i} \gets -1 \text{ if } u_i v_i < 0 \text{ else } 1$
\EndFor
\State \Return $(\hat{P}, \hat{D})$
\end{algorithmic}
\end{algorithm}

\subsection{Greedy Search for the Flat Target}

We choose the flat target $z$ by greedily minimizing the pullback surrogate
\begin{equation}
\bigl\| |x|_{\downarrow} - |H^\top z|_{\downarrow} \bigr\|_2^2,
\label{eq:target_surrogate}
\end{equation}
where $|\cdot|_{\downarrow}$ denotes descending sorting by absolute value. Let $\rho = \|x\|_2$ and $\alpha = \rho / \sqrt d$. Starting from $z^{(0)} = 0$, at step $t$ we consider every still-unassigned coordinate $c$ and both sign choices $s \in \{\pm 1\}$, which induces the candidate update
\begin{equation*}
  \begin{aligned}
    z' &= z^{(t)} + s\alpha e_c, \\
    u' &= H^\top z'.
  \end{aligned}
\end{equation*}
Here $e_c \in \mathbb{R}^d$ denotes the $c$-th standard basis vector. At each step, we pick the candidate with the smallest surrogate value, fix that coordinate, and continue until all $d$ coordinates of $z$ are assigned. We then run the fixed-target alignment core on the final $z$. The full GHA procedure is summarized in \hyperref[alg:gha]{Algorithm~\ref*{alg:gha}}.
\begin{algorithm}
\caption{Greedy Hadamard Alignment}
\label{alg:gha}
\begin{algorithmic}[1]
\State $\rho \gets \|x\|_2$, $\alpha \gets \rho / \sqrt d$
\State $z \gets 0 \in \mathbb{R}^d$, $u \gets 0 \in \mathbb{R}^d$, $\mathcal{C} \gets \{1,2,\ldots,d\}$
\For{$t \gets 1$ \textbf{to} $d$}
  \State $S_t(c, s) := \bigl\| |x|_{\downarrow} - |u + s\alpha H_{c,:}^{\top}|_{\downarrow} \bigr\|_2^2$
  \State $(c_t, s_t) \gets \mathop{\arg\min}\limits_{c \in \mathcal{C},\; s \in \{\pm 1\}} S_t(c, s)$
  \State $z_{c_t} \gets s_t\alpha$
  \State $u \gets u + s_t\alpha H_{c_t,:}^{\top}$
  \State $\mathcal{C} \gets \mathcal{C} \setminus \{c_t\}$
\EndFor
\State \Return $\textsc{SignedPermAlign}(x, z)$
\end{algorithmic}
\end{algorithm}

\section{Extending GHA to LLM Activations}
\label{sec:llm-activations}

The formulation above develops GHA for one vector $x$. In LLM quantization, one shared preconditioner must be reused across many token activations. This turns the problem into calibration. We therefore ask two questions. Can one representative vector summarize activations from one source? How well does that representative transfer across sources?

\subsection{Calibration Representativeness}
\label{sec:calib-shared-preconditioners}
\begin{figure}[b]
\centering
\includegraphics[width=\linewidth]{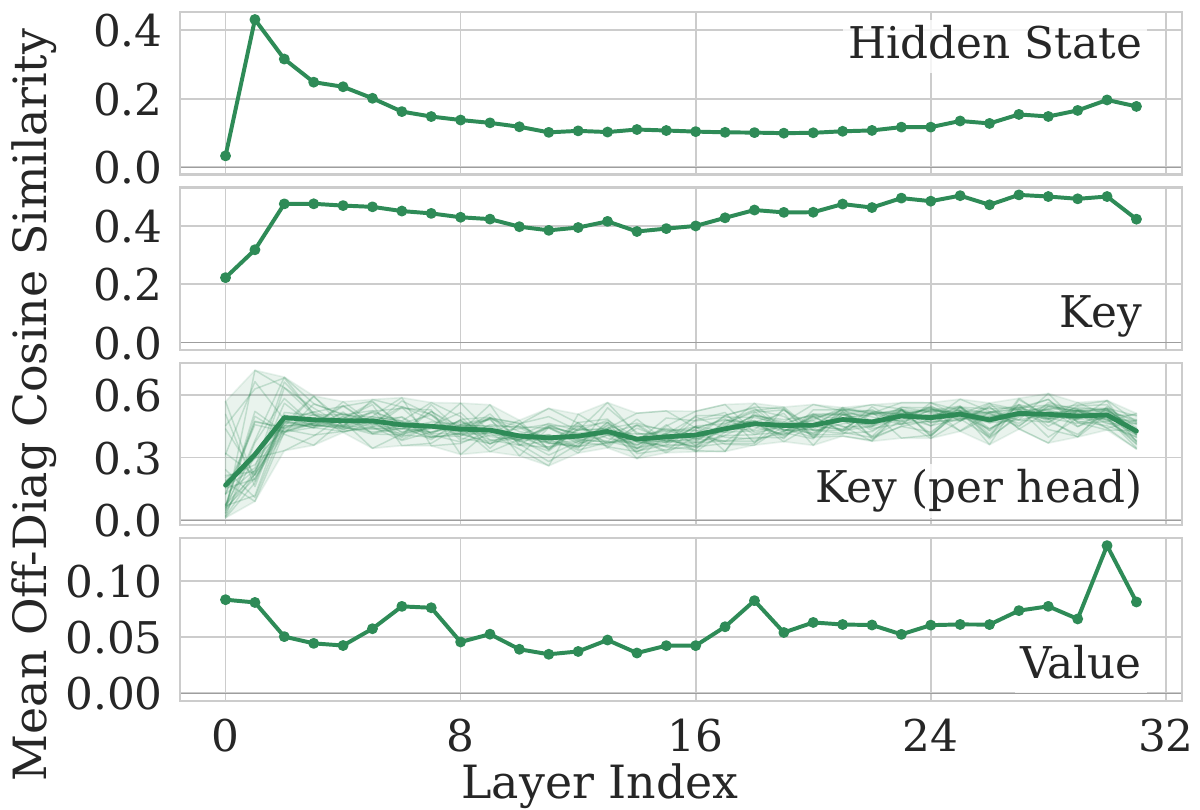}
\caption{Layer-wise mean pairwise cosine similarity of token activations in Llama-2-7B.}
\label{fig:calib-cosine-similarity}
\end{figure}
Given a calibration set
\begin{equation*}
\mathcal{X}_{\mathrm{cal}} = \{x_j\}_{j=1}^N, \quad x_j \in \mathbb{R}^d,
\end{equation*}
the practical task is to construct one pair $(\hat{D},\hat{P})$ that keeps post-transform peaks small across the set. Joint optimization over all inputs is often too expensive, so we approximate the set with one representative vector $x_{\mathrm{rep}}$, run GHA once on $x_{\mathrm{rep}}$, and reuse the resulting $(\hat{P},\hat{D})$ during inference. This approximation is most plausible when token activations still share some directional structure.

We test this by sampling real LLM activations and computing mean pairwise cosine similarity. Fig.~\ref{fig:calib-cosine-similarity} shows the layer-wise values for Key, Value, and hidden states in Llama-2-7b~\citep{touvron2023llama2openfoundation}. The consistently positive values indicate shared directional structure and support the use of one representative calibration vector.

We construct the representative vector by applying a statistic independently to each channel,
\begin{equation*}
\begin{aligned}
 (x_{\mathrm{rep}})_i
 &= \phi\left(\{x_{j,i}\}_{j=1}^{N}\right), \\
 \phi
 &\in \{\operatorname{mean},\operatorname{median},\operatorname{extreme}\},
\end{aligned}
\end{equation*}
where the extreme statistic emphasizes the largest-magnitude channel responses while retaining their signs. We evaluate all three choices in Section~\ref{sec:experiments}. This approach can effectively reduce the post-transform range and quantization error. Appendix~\ref{sec:appendix-calib-shared-dp-more-layers} provides an example on Llama-2-7B hidden states.

\begin{figure}[t]
\centering
\includegraphics[width=\linewidth]{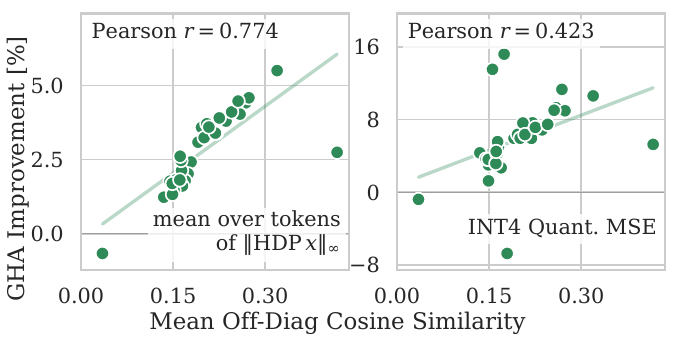}
\caption{Layer-wise median-based GHA improvement over the mean RHT baseline vs. mean pairwise cosine similarity on the input hidden states of Llama-2-7B.}
\label{fig:gha-improvement-vs-cossim}
\end{figure}

Figure~\ref{fig:gha-improvement-vs-cossim} further relates this behavior to directional structure. For Llama-2-7B hidden states, GHA improvement over the mean RHT baseline grows with mean pairwise cosine similarity. The linear fit also suggests that as cosine similarity approaches zero, GHA tends to match RHT rather than underperform it. We therefore use cosine similarity as a practical indicator of representative-vector reliability.

\begin{figure}[t]
\centering
\includegraphics[width=\linewidth]{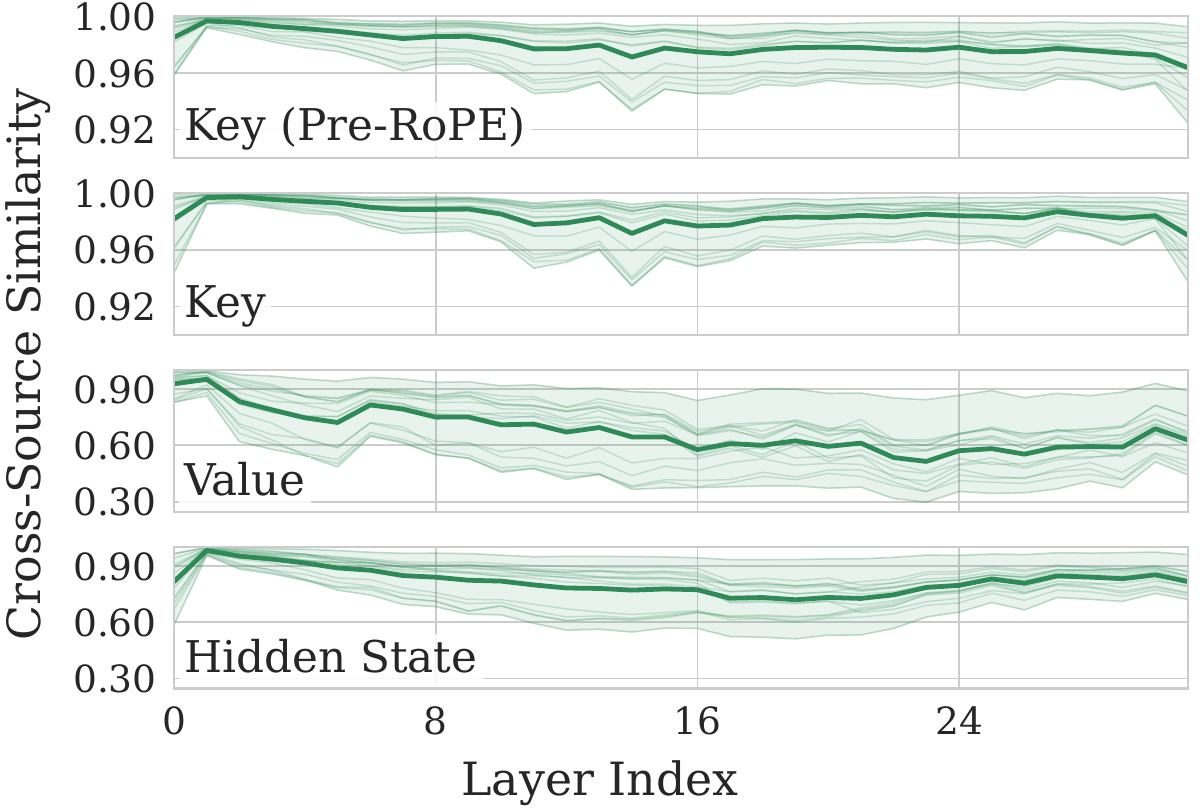}
\caption{Cross-source similarity of the channel-wise median in Llama-2-7B across six Pile sub-categories. Each panel shows the 15 off-diagonal pairwise cosines, their min/max envelope, and their mean.}
\label{fig:activation-source-sensitivity}
\end{figure}

\subsection{Calibration Transfer Across Sources}

The analysis above assumes a fixed calibration set. In practice, however, the preconditioner $(\hat{D},\hat{P})$ is built once and reused. The key question is whether the representative vector $x_{\mathrm{rep}}$ stays similar across data sources. If it does, calibration can transfer. If it does not, GHA becomes much more sensitive to the calibration corpus.

We test this on six categories from the validation split of the uncopyrighted variant of The Pile~\citep{gao2020pile800gbdatasetdiverse}: ArXiv, GitHub, FreeLaw, DM Mathematics, Pile-CC, and Wikipedia. For each category, we sample 128 documents of length at least 2048. For each layer in Llama-2-7B, we take the channel-wise median across the 128 documents to obtain one 4096-dimensional $x_{\mathrm{rep}}$ for each category. We then compute cosine similarity over all 15 cross-category pairs.

Figure~\ref{fig:activation-source-sensitivity} shows two clear patterns. Key activations, before or after RoPE, remain highly stable across sources. Their pairwise cosines stay above 0.92 and vary little. In contrast, Value and hidden-state activations are much more sensitive.

\subsection{Practical Considerations}

\subsubsection{Windowed Greedy Search}
\label{sec:windowed-greedy-search}

For high-dimensional Hadamard transforms in LLMs, the full greedy search in Algorithm~\ref{alg:gha} is expensive because each step evaluates all remaining coordinates and both sign choices. In practice, we use a windowed variant that only considers the first $m$ available coordinates at each step. The surrogate in Eq.~\eqref{eq:target_surrogate} is still evaluated on the full candidate vector. This only reduces the number of candidates examined per step. When $m$ is at least the number of available coordinates, the method becomes the full search.

In our implementation, $m$ follows an anchor-based schedule. Given an anchor $a$, we use $m=a$ when $d \le a$, and otherwise set $m=a^2 / 2^{\lceil \log_2 d \rceil}$. We use $a=1024$ in all experiments.

\subsubsection{Fused Kernel Implementation}
\label{sec:fused-kernel}

A naive implementation such as \verb|had(x[:,p]*d)| in PyTorch applies $\hat{D}$ and $\hat{P}$ as separate preprocessing steps. This can materialize intermediate tensors and make the operation memory-bandwidth bound. We instead fuse both into the Hadamard kernel. $\hat{P}$ is absorbed into the first load, and $\hat{D}$ is applied just before the first butterfly stage. Input data therefore moves from input to output in one read/write pass.

We provide this fused interface in two backends. The CUDA backend extends \citet{dao2023fasthadamard} with an indexed gather and an in-register sign flip. The CPU backend mirrors the same design on AVX-512. The overhead over a plain Hadamard transform is small, and the fused version is much faster than a dense \verb|matmul| baseline.

\begin{table*}[h]
\centering
\scriptsize
\setlength{\tabcolsep}{3.6pt}
\renewcommand{\arraystretch}{0.9}
\resizebox{\linewidth}{!}{%
\begin{tabular}{llcccccc}
\toprule
\multirow{2}{*}{Model} & \multirow{2}{*}{Method} & \multicolumn{2}{c}{Post-RoPE} & \multicolumn{2}{c}{Pre-RoPE: sequential prefill} & \multicolumn{2}{c}{Pre-RoPE: independent prefill} \\
\cmidrule(lr){3-4}\cmidrule(lr){5-6}\cmidrule(lr){7-8}
 & & PL & PH & PL & PH & PL & PH \\
\midrule
\multirow{11}{*}{LLaMA-3.1 8B}
 & FP16 & \multicolumn{6}{c}{95.71} \\
 & Direct Quant. & 87.44 & 87.44 & 63.86 & 63.86 & 88.90 & 88.90 \\
 & RHT & 94.25$\pm$0.28 & 92.99$\pm$0.39 & 83.12$\pm$1.39 & 79.23$\pm$0.79 & 94.88$\pm$0.20 & 94.07$\pm$0.20 \\
\cmidrule(lr){2-8}
 & GHA (mean) & \underline{\textbf{94.39$\pm$0.22}} & \underline{\textbf{93.51$\pm$0.22}} & \textbf{84.61$\pm$0.93} & \textbf{79.63$\pm$2.04} & \underline{\textbf{95.08$\pm$0.09}} & \textbf{94.28$\pm$0.17} \\
 & GHA (median) & \textbf{94.26$\pm$0.13} & \textbf{93.30$\pm$0.52} & \textbf{84.77$\pm$0.49} & \textbf{80.00$\pm$1.61} & \textbf{94.90$\pm$0.12} & \underline{\textbf{94.35$\pm$0.28}} \\
 & GHA (extreme) & 94.07$\pm$0.23 & \textbf{93.07$\pm$0.38} & \textbf{84.38$\pm$0.80} & \textbf{80.67$\pm$1.21} & 94.81$\pm$0.22 & \textbf{94.11$\pm$0.31} \\
 & DFRot & 94.06$\pm$0.33 & 91.77$\pm$0.75 & \underline{\textbf{86.13$\pm$1.37}} & 77.96$\pm$1.68 & 94.51$\pm$0.23 & 92.29$\pm$0.39 \\
 & ButterflyQuant & 93.61$\pm$0.26 & \textbf{93.01$\pm$0.54} & 81.71$\pm$1.60 & 72.25$\pm$2.46 & 94.77$\pm$0.18 & 94.04$\pm$0.26 \\
 & GSR & -- & \textbf{93.23} & -- & \underline{\textbf{81.13}} & -- & 93.91 \\
 & MassDiff & 94.14$\pm$0.24 & -- & \textbf{85.04$\pm$0.72} & -- & \textbf{94.96$\pm$0.10} & -- \\
 & MassDiff+GHA & \textbf{94.27$\pm$0.23} & -- & \textbf{85.27$\pm$0.70} & -- & \textbf{94.96$\pm$0.10} & -- \\
\midrule
\multirow{11}{*}{Qwen3 4B}
 & FP16 & \multicolumn{6}{c}{93.36} \\
 & Direct Quant. & 84.27 & 84.27 & 57.39 & 57.39 & 84.35 & 84.35 \\
 & RHT & 91.53$\pm$0.45 & 90.36$\pm$0.40 & 78.61$\pm$1.90 & 74.25$\pm$0.69 & 92.14$\pm$0.26 & 90.95$\pm$0.32 \\
\cmidrule(lr){2-8}
 & GHA (mean) & \textbf{91.89$\pm$0.30} & \textbf{91.02$\pm$0.18} & 76.07$\pm$3.30 & \underline{\textbf{78.29$\pm$1.13}} & \textbf{92.22$\pm$0.37} & \underline{\textbf{91.63$\pm$0.27}} \\
 & GHA (median) & \textbf{91.83$\pm$0.24} & \underline{\textbf{91.14$\pm$0.38}} & 76.53$\pm$1.66 & \textbf{77.79$\pm$1.52} & \textbf{92.23$\pm$0.18} & \textbf{91.48$\pm$0.37} \\
 & GHA (extreme) & \underline{\textbf{91.95$\pm$0.34}} & \textbf{91.01$\pm$0.30} & \textbf{79.99$\pm$3.23} & \textbf{77.11$\pm$1.30} & \textbf{92.26$\pm$0.15} & \textbf{91.55$\pm$0.41} \\
 & DFRot & \textbf{91.60$\pm$0.17} & 89.49$\pm$0.47 & \underline{\textbf{81.73$\pm$1.96}} & 70.77$\pm$1.95 & 91.97$\pm$0.20 & 89.65$\pm$0.62 \\
 & ButterflyQuant & \textbf{91.71$\pm$0.29} & \textbf{90.72$\pm$0.38} & 74.64$\pm$3.75 & 67.52$\pm$3.68 & 92.00$\pm$0.23 & 90.55$\pm$0.39 \\
 & GSR & -- & \textbf{90.78} & -- & \textbf{74.69} & -- & \textbf{91.46} \\
 & MassDiff & 91.51$\pm$0.36 & -- & \textbf{81.04$\pm$1.82} & -- & \underline{\textbf{92.27$\pm$0.29}} & -- \\
 & MassDiff+GHA & \textbf{91.60$\pm$0.32} & -- & \textbf{79.97$\pm$2.24} & -- & \textbf{92.26$\pm$0.28} & -- \\
\bottomrule
\end{tabular}%
}
\caption{Overall RULER-4096~\citep{hsieh2024ruler} accuracy under 2-bit asymmetric KV-cache quantization (keys: per-channel; values: per-token). PL and PH denote per-layer and per-head transforms. Pre-RoPE results are reported with both sequential and independent prefill. Direct Quant. uses no preconditioning. For stochastic methods, we report the mean $\pm$ standard deviation over 10 calibration seeds; GSR is deterministic. Within each model and column, quantized results above RHT are bolded, and the best quantized result is underlined.}
\label{tab:kv-ruler-2bit-overall}
\end{table*}

\section{Experiments}
\label{sec:experiments}

\subsection{KV Cache Quantization}

The cross-source transferability observed in Section~\ref{sec:llm-activations} allows us to evaluate KV-cache quantization on RULER-4096 without calibrating on RULER data. We evaluate LLaMA-3.1 8B Instruct~\citep{grattafiori2024llama3herdmodels} and Qwen3 4B~\citep{yang2025qwen3technicalreport}. We calibrate GHA on 128 WikiText-2 training sequences of length 4096.

For post-RoPE quantization, we run prefill without KV quantization, then quantize and dequantize the prompt cache for decoding. For pre-RoPE quantization, both protocols quantize keys before RoPE. In \emph{sequential prefill}, each layer computes prompt attention with quantized and dequantized keys and values, so quantization can affect the inputs to later layers. In \emph{independent prefill}, the quantized and dequantized copies are written to the cache after prefill without affecting prompt attention. Independent prefill better reflects deployment settings in which prompt attention uses unquantized keys and values and only the stored KV cache is quantized. Unless otherwise noted, pre-RoPE results use sequential prefill.

\subsubsection{2-Bit RULER-4096 Evaluation}

We evaluate per-layer (PL) and per-head (PH) transformations applied either before or after RoPE. For GHA, we compare mean, median, and extreme representative vectors. The mean is streamed over all tokens. For median and extreme, we first compute a within-sequence channel-wise median or signed maximum-magnitude value, respectively, and then take the median across sequences. This avoids storing all token activations.

GSR~\citep{choi-etal-2025-grouped} uses 128-dimensional Walsh blocks aligned with attention heads, so we report it under PH. MassDiff instead reblocks channels globally before per-head transforms, so we report MassDiff and MassDiff+GHA under PL, although the latter refits GHA per head.

Table~\ref{tab:kv-ruler-2bit-overall} shows that the best GHA representative achieves higher mean accuracy than RHT in all 12 model-setting combinations, although the most effective aggregation varies by model and setting. GHA is strongest among the standalone methods in both post-RoPE PH settings. For pre-RoPE PL, DFRot has the highest mean on both models with sequential prefill; with independent prefill, GHA leads on LLaMA and MassDiff on Qwen3. Adding a per-head GHA refit improves three of the six MassDiff results: both post-RoPE settings and LLaMA pre-RoPE with sequential prefill. GHA is training-free and calibrates substantially faster than DFRot and ButterflyQuant (Appendix~\ref{sec:appendix-calibration-cost}).

\subsubsection{Comparison with RotateKV}

\begin{table}[h!]
\centering
\small
\setlength{\tabcolsep}{5pt}
\begin{tabular}{llcc}
\toprule
Model & Method & Post-RoPE & Pre-RoPE \\
\midrule
\multirow{7}{*}{L-8B}
 & RHT & 83.29$\pm$0.66 & 15.53$\pm$1.71 \\
\cmidrule(lr){2-4}
 & GHA (PH) & 81.98$\pm$0.59 & \textbf{37.66$\pm$2.60} \\
 & GHA (PL) & \textbf{88.73$\pm$0.38} & \textbf{48.62$\pm$1.33} \\
 & GHA+$D_{\mathrm{out}}$ & \textbf{89.44$\pm$0.34} & \textbf{69.44$\pm$0.59} \\
 & GHA+$(DP)_{\mathrm{out}}$ & \underline{\textbf{92.54$\pm$0.23}} & \underline{\textbf{74.48$\pm$1.14}} \\
 & RotateKV & \textbf{92.07$\pm$0.13} & \textbf{67.04$\pm$1.22} \\
 & GHA+RotateKV & \textbf{92.43$\pm$0.29} & \textbf{72.59$\pm$1.39} \\
\midrule
\multirow{7}{*}{Q-4B}
 & RHT & 16.47$\pm$13.82 & 0.39$\pm$0.39 \\
\cmidrule(lr){2-4}
 & GHA (PH) & \textbf{84.29$\pm$1.51} & \textbf{28.83$\pm$4.30} \\
 & GHA (PL) & 13.72$\pm$6.26 & \textbf{17.07$\pm$13.78} \\
 & GHA+$D_{\mathrm{out}}$ & \textbf{87.64$\pm$0.70} & \underline{\textbf{59.63$\pm$3.24}} \\
 & GHA+$(DP)_{\mathrm{out}}$ & \underline{\textbf{88.17$\pm$1.30}} & \textbf{54.50$\pm$3.45} \\
 & RotateKV & \textbf{85.67$\pm$0.38} & \textbf{50.39$\pm$1.20} \\
 & GHA+RotateKV & \textbf{87.72$\pm$1.06} & \textbf{57.95$\pm$2.59} \\
\bottomrule
\end{tabular}
\caption{RULER-4096 accuracy under 2-bit asymmetric KV-cache quantization (Keys and Values: per-token; block size 128). L-8B and Q-4B denote LLaMA-3.1 8B and Qwen3 4B. All GHA variants use median calibration. Results are mean $\pm$ standard deviation over 10 calibration seeds. Results above RHT are bolded; the best in each column is also underlined.}
\label{tab:kv-ruler-rotatekv}
\end{table}

RotateKV applies channel reordering after the Hadamard transform and before quantization. Since it operates on the output side while GHA preconditions the input, a direct comparison is less informative than their combination. Inspired by RotateKV, we also test $D_{\mathrm{out}}$, which applies calibrated sign flips without reordering, and $(DP)_{\mathrm{out}}$, which further reorders channels globally across heads by descending output magnitude. Table~\ref{tab:kv-ruler-rotatekv} shows that GHA+RotateKV outperforms RotateKV in all four settings, indicating that input-side GHA and post-Hadamard reordering are complementary. GHA+$(DP)_{\mathrm{out}}$ performs best in three settings, but adding $P_{\mathrm{out}}$ hurts Qwen3 pre-RoPE.

\subsubsection{Cross-Task Transfer to GSM8K}

We directly reuse the preconditioners $(D,P)$ calibrated in the RULER experiments and evaluate LLaMA-3.1 8B Instruct on GSM8K~\citep{cobbe2021training}, without GSM8K-specific calibration. Table~\ref{tab:kv-gsm8k-2bit} shows that the better GHA representative outperforms RHT in all settings. Median is best in 3 settings, while extreme is best for pre-RoPE PH.

\begin{table}[t]
\centering
\scriptsize
\setlength{\tabcolsep}{3pt}
\resizebox{\linewidth}{!}{%
\begin{tabular}{lcccc}
\toprule
Method & Post-PL & Post-PH & Pre-PL & Pre-PH \\
\midrule
FP16 & \multicolumn{4}{c}{84.00} \\
RHT & 73.03$\pm$1.57 & 72.84$\pm$0.87 & 60.25$\pm$1.81 & 58.71$\pm$2.56 \\
\midrule
GHA (m) & \underline{\textbf{73.94$\pm$1.17}} & \underline{\textbf{73.37$\pm$1.09}} & \underline{\textbf{62.32$\pm$1.75}} & 56.84$\pm$2.88 \\
GHA (e) & 72.11$\pm$2.67 & 71.87$\pm$2.16 & \textbf{60.81$\pm$1.71} & \underline{\textbf{59.76$\pm$2.12}} \\
\bottomrule
\end{tabular}%
}
\caption{GSM8K accuracy under 2-bit asymmetric KV-cache quantization. GHA (m) and GHA (e) use median and extreme representatives, respectively. Results are mean $\pm$ std over 10 seeds. Results above RHT are bolded; the best in each column is also underlined.}
\label{tab:kv-gsm8k-2bit}
\end{table}

\subsection{Hidden State Quantization}
\label{sec:hidden-state-quantization}

\begin{table*}[!b]
\centering

\small
\setlength{\tabcolsep}{4.0pt}
\resizebox{\linewidth}{!}{%
\begin{tabular}{llllllll}
\toprule
Metric & Setting & Method & LLaMA-2 7B & LLaMA-2 13B & LLaMA-2 70B & LLaMA-3 8B & LLaMA-3 70B \\
\midrule[\heavyrulewidth]
\multirow{10}{*}{PPL} & \multirow{2}{*}{RTN}
& QuaRot (RHT) & \textbf{8.235}$\pm$0.651 & \textbf{6.122}$\pm$0.067 & \textbf{4.123}$\pm$0.019 & 10.777$\pm$0.373 & \textbf{45.409}$\pm$9.809 \\
& & QuaRot+GHA & 8.295$\pm$0.386 & 6.160$\pm$0.052 & 4.141$\pm$0.023 & \textbf{10.602}$\pm$0.396 & 47.565$\pm$7.237 \\
\cmidrule(lr){2-8}
& \multirow{2}{*}{GPTQ}
& QuaRot (RHT) & 6.116$\pm$0.015 & 5.381$\pm$0.011 & 3.793$\pm$0.009 & 8.198$\pm$0.052 & \textbf{6.520}$\pm$0.126 \\
& & QuaRot+GHA & \textbf{6.100}$\pm$0.013 & \textbf{5.367}$\pm$0.006 & \textbf{3.781}$\pm$0.007 & \textbf{8.135}$\pm$0.041 & 7.365$\pm$0.356 \\
\cmidrule(lr){2-8}
& \multirow{2}{*}{GPTQ-G}
& QuaRot (RHT) & 5.933$\pm$0.019 & 5.251$\pm$0.016 & 3.605$\pm$0.005 & 7.340$\pm$0.022 & 5.546$\pm$0.115 \\
& & QuaRot+GHA & \textbf{5.923}$\pm$0.013 & \textbf{5.228}$\pm$0.008 & \textbf{3.589}$\pm$0.003 & \textbf{7.299}$\pm$0.021 & \textbf{5.448}$\pm$0.121 \\
\cmidrule(lr){2-8}
& \multirow{2}{*}{W16}
& QuaRot (RHT) & \textbf{5.905}$\pm$0.010 & 5.226$\pm$0.010 & 3.668$\pm$0.006 & 7.620$\pm$0.035 & \textbf{5.463}$\pm$0.095 \\
& & QuaRot+GHA & 5.908$\pm$0.011 & \textbf{5.217}$\pm$0.004 & \textbf{3.657}$\pm$0.005 & \textbf{7.572}$\pm$0.017 & 5.906$\pm$0.193 \\
\cmidrule(lr){2-8}
& \multirow{2}{*}{W16-G}
& QuaRot (RHT) & \textbf{5.769}$\pm$0.014 & 5.127$\pm$0.010 & 3.508$\pm$0.004 & 6.979$\pm$0.017 & 4.834$\pm$0.070 \\
& & QuaRot+GHA & 5.770$\pm$0.012 & \textbf{5.115}$\pm$0.007 & \textbf{3.493}$\pm$0.004 & \textbf{6.946}$\pm$0.012 & \textbf{4.705}$\pm$0.090 \\
\midrule[\heavyrulewidth]
\multirow{10}{*}{KLD} & \multirow{2}{*}{RTN}
& QuaRot (RHT) & \textbf{0.4007}$\pm$0.0763 & \textbf{0.2177}$\pm$0.0101 & \textbf{0.2115}$\pm$0.0044 & 0.5570$\pm$0.0335 & \textbf{2.7216}$\pm$0.2257 \\
& & QuaRot+GHA & 0.4088$\pm$0.0476 & 0.2258$\pm$0.0077 & 0.2163$\pm$0.0039 & \textbf{0.5413}$\pm$0.0354 & 2.7811$\pm$0.1561 \\
\cmidrule(lr){2-8}
& \multirow{2}{*}{GPTQ}
& QuaRot (RHT) & 0.1092$\pm$0.0011 & 0.0935$\pm$0.0016 & 0.1308$\pm$0.0008 & 0.2893$\pm$0.0057 & \textbf{0.8220}$\pm$0.0186 \\
& & QuaRot+GHA & \textbf{0.1074}$\pm$0.0018 & \textbf{0.0913}$\pm$0.0010 & \textbf{0.1277}$\pm$0.0012 & \textbf{0.2818}$\pm$0.0048 & 0.9420$\pm$0.0461 \\
\cmidrule(lr){2-8}
& \multirow{2}{*}{GPTQ-G}
& QuaRot (RHT) & 0.0798$\pm$0.0014 & 0.0705$\pm$0.0014 & 0.0807$\pm$0.0014 & 0.1811$\pm$0.0027 & 0.6644$\pm$0.0195 \\
& & QuaRot+GHA & \textbf{0.0776}$\pm$0.0013 & \textbf{0.0666}$\pm$0.0009 & \textbf{0.0761}$\pm$0.0004 & \textbf{0.1746}$\pm$0.0022 & \textbf{0.6473}$\pm$0.0229 \\
\cmidrule(lr){2-8}
& \multirow{2}{*}{W16}
& QuaRot (RHT) & \textbf{0.0742}$\pm$0.0009 & 0.0647$\pm$0.0011 & 0.0970$\pm$0.0006 & 0.2159$\pm$0.0040 & \textbf{0.6481}$\pm$0.0174 \\
& & QuaRot+GHA & 0.0746$\pm$0.0015 & \textbf{0.0636}$\pm$0.0004 & \textbf{0.0944}$\pm$0.0007 & \textbf{0.2098}$\pm$0.0019 & 0.7246$\pm$0.0309 \\
\cmidrule(lr){2-8}
& \multirow{2}{*}{W16-G}
& QuaRot (RHT) & 0.0517$\pm$0.0008 & 0.0470$\pm$0.0010 & 0.0535$\pm$0.0013 & 0.1292$\pm$0.0021 & 0.5285$\pm$0.0138 \\
& & QuaRot+GHA & \textbf{0.0515}$\pm$0.0006 & \textbf{0.0441}$\pm$0.0006 & \textbf{0.0497}$\pm$0.0005 & \textbf{0.1241}$\pm$0.0012 & \textbf{0.5024}$\pm$0.0192 \\
\bottomrule
\end{tabular}%
}
\caption{WikiText-2 language-modeling results for hidden-state quantization at sequence length 2048. PPL is perplexity and KLD is KL divergence of logits. Both methods report mean $\pm$ standard deviation across ten seeds. Lower is better, and better mean values within each model and setting are bolded.}
\label{tab:hidden-language-modeling}
\end{table*}

The representative-vector approximation is still useful for hidden states, but this setting is less favorable than KV-cache quantization. Hidden states have lower cosine similarity than Keys. They are also more sensitive to the calibration source. We therefore expect gains when calibration is well matched, but not in every model and task.

In this section, we use the same GPTQ~\citep{frantar2023optq} calibration setting as QuaRot. We sample 128 sequences of length 2048 from the WikiText-2 training set. We then replace the hidden-state RHT in the QuaRot pipeline with the GHA-calibrated transform. All settings except the W16-prefixed controls use W4A4KV4 quantization. All other activation and weight quantization settings stay the same.

\begin{table*}[b]
\centering

\small
\setlength{\tabcolsep}{3.8pt}
\resizebox{\linewidth}{!}{%
\begin{tabular}{llllllllll}
\toprule
Model & Setting & Method & PIQA & HellaSwag & ARC-e & ARC-c & WinoGrande & LAMBADA & Avg \\
\midrule[\heavyrulewidth]
\multirow{10}{*}{\raisebox{-1.5ex}{7B}} & \multirow{2}{*}{RTN} & QuaRot (RHT) & 73.60$\pm$1.02 & 65.31$\pm$1.73 & 61.55$\pm$2.33 & 36.69$\pm$1.52 & 61.47$\pm$1.66 & 57.96$\pm$3.64 & 59.43$\pm$1.59 \\
 &  & QuaRot+GHA & \textbf{73.78}$\pm$0.93 & \textbf{65.52}$\pm$1.24 & \textbf{62.02}$\pm$2.68 & \textbf{37.47}$\pm$1.50 & \textbf{61.55}$\pm$2.12 & \textbf{58.38}$\pm$4.75 & \textbf{59.79}$\pm$1.68 \\
\cmidrule(lr){2-10}
 & \multirow{2}{*}{GPTQ} & QuaRot (RHT) & 74.04$\pm$8.44 & 68.18$\pm$13.57 & 64.73$\pm$13.67 & 40.62$\pm$4.10 & 64.30$\pm$4.94 & 64.02$\pm$22.05 & 62.65$\pm$11.11 \\
 &  & QuaRot+GHA & \textbf{76.62}$\pm$0.45 & \textbf{72.47}$\pm$0.41 & \textbf{69.44}$\pm$1.22 & \textbf{42.53}$\pm$0.73 & \textbf{65.40}$\pm$0.89 & \textbf{71.32}$\pm$0.65 & \textbf{66.30}$\pm$0.30 \\
\cmidrule(lr){2-10}
& \multirow{2}{*}{GPTQ-G} & QuaRot (RHT) & 77.18$\pm$0.46 & 73.22$\pm$0.21 & \textbf{71.34}$\pm$0.87 & 42.66$\pm$0.96 & 67.02$\pm$0.94 & \textbf{72.04}$\pm$0.53 & 67.24$\pm$0.36 \\
 &  & QuaRot+GHA & \textbf{77.73}$\pm$0.51 & \textbf{73.52}$\pm$0.22 & 71.16$\pm$0.74 & \textbf{43.34}$\pm$0.95 & \textbf{67.05}$\pm$0.67 & 71.56$\pm$0.64 & \textbf{67.39}$\pm$0.33 \\
\cmidrule(lr){2-10}
 & \multirow{2}{*}{W16} & QuaRot (RHT) & 77.24$\pm$0.41 & 73.85$\pm$0.21 & \textbf{70.91}$\pm$0.68 & 42.66$\pm$0.54 & 66.40$\pm$1.03 & 71.77$\pm$0.41 & 67.14$\pm$0.28 \\
 &  & QuaRot+GHA & \textbf{77.38}$\pm$0.52 & \textbf{74.00}$\pm$0.25 & 70.53$\pm$0.69 & \textbf{43.04}$\pm$0.62 & \textbf{66.93}$\pm$0.93 & \textbf{72.18}$\pm$0.49 & \textbf{67.34}$\pm$0.38 \\
\cmidrule(lr){2-10}
& \multirow{2}{*}{W16-G} & QuaRot (RHT) & \textbf{77.79}$\pm$0.40 & 74.38$\pm$0.18 & \textbf{72.48}$\pm$0.40 & \textbf{44.47}$\pm$0.41 & 67.62$\pm$0.50 & \textbf{72.60}$\pm$0.38 & \textbf{68.23}$\pm$0.17 \\
 &  & QuaRot+GHA & 77.76$\pm$0.27 & \textbf{74.67}$\pm$0.18 & 72.19$\pm$0.44 & 44.17$\pm$0.76 & \textbf{68.18}$\pm$1.14 & 72.37$\pm$0.42 & 68.22$\pm$0.33 \\
\midrule[\heavyrulewidth]
\multirow{10}{*}{\raisebox{-1.5ex}{13B}} & \multirow{2}{*}{RTN} & QuaRot (RHT) & 76.90$\pm$0.63 & 72.91$\pm$1.02 & 71.08$\pm$1.47 & \textbf{44.18}$\pm$0.98 & 67.50$\pm$1.10 & \textbf{70.34}$\pm$1.13 & 67.15$\pm$0.49 \\
 &  & QuaRot+GHA & \textbf{77.42}$\pm$0.48 & \textbf{73.67}$\pm$0.77 & \textbf{71.22}$\pm$1.96 & 43.77$\pm$1.61 & \textbf{67.97}$\pm$0.72 & 69.45$\pm$1.09 & \textbf{67.25}$\pm$0.77 \\
\cmidrule(lr){2-10}
 & \multirow{2}{*}{GPTQ} & QuaRot (RHT) & 78.23$\pm$0.55 & 76.17$\pm$0.41 & \textbf{73.56}$\pm$1.10 & \textbf{46.49}$\pm$1.37 & 69.66$\pm$0.85 & 74.03$\pm$0.58 & 69.69$\pm$0.44 \\
 &  & QuaRot+GHA & \textbf{78.58}$\pm$0.33 & \textbf{76.99}$\pm$0.29 & 73.08$\pm$1.30 & 46.01$\pm$0.62 & \textbf{70.13}$\pm$0.53 & \textbf{74.25}$\pm$0.58 & \textbf{69.84}$\pm$0.29 \\
\cmidrule(lr){2-10}
& \multirow{2}{*}{GPTQ-G} & QuaRot (RHT) & 78.93$\pm$0.67 & 76.93$\pm$0.27 & \textbf{75.06}$\pm$0.79 & \textbf{47.69}$\pm$0.97 & 70.68$\pm$0.87 & 75.18$\pm$0.32 & 70.74$\pm$0.36 \\
 &  & QuaRot+GHA & \textbf{79.39}$\pm$0.49 & \textbf{77.50}$\pm$0.18 & 74.80$\pm$0.99 & 47.31$\pm$0.91 & \textbf{71.35}$\pm$0.47 & \textbf{75.40}$\pm$0.29 & \textbf{70.96}$\pm$0.24 \\
\cmidrule(lr){2-10}
 & \multirow{2}{*}{W16} & QuaRot (RHT) & 79.07$\pm$0.50 & 77.37$\pm$0.20 & \textbf{74.65}$\pm$0.46 & \textbf{47.44}$\pm$0.83 & 70.39$\pm$0.80 & \textbf{74.87}$\pm$0.51 & 70.63$\pm$0.30 \\
 &  & QuaRot+GHA & \textbf{79.30}$\pm$0.31 & \textbf{78.01}$\pm$0.23 & 74.57$\pm$0.68 & 47.12$\pm$0.73 & \textbf{70.92}$\pm$1.10 & 74.79$\pm$0.28 & \textbf{70.79}$\pm$0.22 \\
\cmidrule(lr){2-10}
& \multirow{2}{*}{W16-G} & QuaRot (RHT) & \textbf{79.68}$\pm$0.24 & 77.97$\pm$0.22 & \textbf{75.91}$\pm$0.61 & \textbf{48.24}$\pm$0.78 & 70.70$\pm$0.78 & 75.37$\pm$0.47 & 71.31$\pm$0.23 \\
 &  & QuaRot+GHA & 79.66$\pm$0.34 & \textbf{78.49}$\pm$0.12 & 75.47$\pm$0.31 & 47.93$\pm$0.74 & \textbf{71.81}$\pm$0.68 & \textbf{75.44}$\pm$0.46 & \textbf{71.47}$\pm$0.23 \\
\midrule[\heavyrulewidth]
\multirow{10}{*}{\raisebox{-1.5ex}{8B}} & \multirow{2}{*}{RTN} & QuaRot (RHT) & 71.97$\pm$0.95 & 67.30$\pm$1.17 & 62.87$\pm$2.48 & 38.31$\pm$2.45 & 62.91$\pm$1.35 & 57.91$\pm$2.74 & 60.21$\pm$1.09 \\
 &  & QuaRot+GHA & \textbf{72.56}$\pm$1.04 & \textbf{68.58}$\pm$0.97 & \textbf{63.91}$\pm$1.71 & \textbf{38.96}$\pm$1.33 & \textbf{63.97}$\pm$1.27 & \textbf{59.47}$\pm$1.96 & \textbf{61.24}$\pm$0.79 \\
\cmidrule(lr){2-10}
 & \multirow{2}{*}{GPTQ} & QuaRot (RHT) & \textbf{75.69}$\pm$0.77 & 73.09$\pm$0.68 & 69.89$\pm$1.66 & \textbf{44.36}$\pm$1.46 & 66.74$\pm$0.89 & 67.42$\pm$0.71 & 66.20$\pm$0.64 \\
 &  & QuaRot+GHA & 75.38$\pm$0.47 & \textbf{73.28}$\pm$0.42 & \textbf{69.90}$\pm$0.95 & 44.16$\pm$0.71 & \textbf{67.30}$\pm$1.12 & \textbf{68.00}$\pm$0.86 & \textbf{66.34}$\pm$0.25 \\
\cmidrule(lr){2-10}
& \multirow{2}{*}{GPTQ-G} & QuaRot (RHT) & \textbf{78.04}$\pm$0.37 & \textbf{75.73}$\pm$0.29 & \textbf{74.89}$\pm$1.15 & 48.03$\pm$0.74 & 69.42$\pm$0.85 & \textbf{71.27}$\pm$0.96 & 69.56$\pm$0.43 \\
 &  & QuaRot+GHA & 77.68$\pm$0.43 & 75.55$\pm$0.38 & 74.33$\pm$1.45 & \textbf{48.88}$\pm$0.89 & \textbf{70.62}$\pm$0.98 & 70.93$\pm$0.75 & \textbf{69.67}$\pm$0.46 \\
\cmidrule(lr){2-10}
 & \multirow{2}{*}{W16} & QuaRot (RHT) & \textbf{76.98}$\pm$0.46 & 75.01$\pm$0.37 & 72.78$\pm$1.13 & 46.60$\pm$0.94 & 67.97$\pm$0.87 & 69.46$\pm$0.91 & 68.13$\pm$0.42 \\
 &  & QuaRot+GHA & 76.65$\pm$0.54 & \textbf{75.24}$\pm$0.18 & \textbf{73.39}$\pm$0.91 & \textbf{47.41}$\pm$0.83 & \textbf{68.30}$\pm$0.98 & \textbf{69.60}$\pm$0.66 & \textbf{68.43}$\pm$0.28 \\
\cmidrule(lr){2-10}
& \multirow{2}{*}{W16-G} & QuaRot (RHT) & \textbf{78.72}$\pm$0.47 & \textbf{77.03}$\pm$0.31 & \textbf{76.30}$\pm$0.94 & \textbf{50.83}$\pm$0.99 & 70.93$\pm$0.72 & \textbf{72.41}$\pm$0.67 & \textbf{71.04}$\pm$0.27 \\
 &  & QuaRot+GHA & 78.28$\pm$0.51 & \textbf{77.03}$\pm$0.29 & 75.22$\pm$1.38 & 50.53$\pm$1.20 & \textbf{71.06}$\pm$0.92 & 72.12$\pm$0.51 & 70.71$\pm$0.44 \\
\bottomrule
\end{tabular}%
}
\caption{Zero-shot accuracy (\%) for hidden-state quantization on PIQA, HellaSwag, ARC-e, ARC-c, WinoGrande, and LAMBADA. Both methods report mean $\pm$ standard deviation across ten seeds. Higher is better, and better mean values within each model and setting are bolded.}
\label{tab:hidden-zero-shot}
\end{table*}

\subsubsection{Language Modeling}

For language modeling, we follow the QuaRot evaluation protocol across several models and quantization settings. On WikiText-2, we report perplexity and the KL divergence of logits. Perplexity measures errors on the correct next token. KL divergence measures distortion of the full output distribution. We evaluate RTN, GPTQ, and GPTQ-G. The suffix G means grouped quantization with group size 128. Thus, GPTQ-G uses weight group size 128, and W16-G keeps weights in FP16 while using activation group size 128. We also include the no-weight controls W16 and W16-G, so we can isolate the effect of hidden-state quantization. For both the reproduced QuaRot baseline and QuaRot+GHA, we report mean $\pm$ standard deviation across ten seeds. Table~\ref{tab:hidden-language-modeling} shows the results.

Table~\ref{tab:hidden-language-modeling} shows that the gains are setting dependent. GHA reduces perplexity in 17 of 25 model-setting pairs and KL divergence in 18 of 25. They are most consistent under grouped quantization. GPTQ-G improves both metrics for all five models, while W16-G improves KL divergence for all five and perplexity for four. In contrast, RTN improves only for LLaMA-3 8B. The clearest remaining exception is LLaMA-3 70B under RTN, GPTQ, and W16, where GHA degrades both metrics. This concentration of gains in the grouped settings, together with the weaker 70B results, is consistent with the lower hidden-state cosine similarity of the 70B models shown in Appendix~\ref{sec:appendix-hidden-cosine-all-models}.
\subsubsection{Zero-Shot Tasks}

We also evaluate hidden-state quantization on zero-shot tasks. This lets us test whether the same preconditioners still help beyond WikiText-2 perplexity. We report results for LLaMA-2 7B, LLaMA-2 13B, and LLaMA-3 8B. We keep the same GHA calibration protocol instead of adding task-specific calibration data. This keeps the setup consistent with the rest of the paper and tests robustness under one practical recipe.

As in language modeling, we do not expect gains on every model and task. Table~\ref{tab:hidden-zero-shot} reports PIQA, HellaSwag, ARC-e, ARC-c, WinoGrande, LAMBADA, and their average. GHA improves the average accuracy in 13 of the 15 model-setting combinations. It improves all five settings for LLaMA-2 13B and four of five for both LLaMA-2 7B and LLaMA-3 8B. The two exceptions are W16-G, where LLaMA-2 7B is effectively tied and LLaMA-3 8B favors QuaRot. The large LLaMA-2 7B GPTQ difference is partly driven by one QuaRot seed that collapses across all six tasks, so it indicates sensitivity to the random rotation rather than a typical per-seed gain. Together with the language-modeling results, these numbers support the view from Section~\ref{sec:llm-activations}: hidden-state gains are setting dependent, but are most consistent under grouped quantization, and GHA can avoid severe random-seed failures in some settings. Appendix~\ref{sec:appendix-spinquant-comparison} reports a separate W4A4KV4 evaluation implemented in the SpinQuant codebase.

\begin{table*}[t]
\centering

\small
\setlength{\tabcolsep}{3.5pt}
\resizebox{\linewidth}{!}{%
\begin{tabular}{llcccccccc}
\toprule
device & dtype & 64 & 128 & 256 & 512 & 1024 & 2048 & 4096 & 8192 \\
\toprule
\multirow{3}{*}{GPU} & BF16 & \textbf{1.14} {\scriptsize(1.10)} & \textbf{1.11} {\scriptsize(1.10)} & \textbf{1.14} {\scriptsize(1.06)} & \textbf{1.26} {\scriptsize(1.11)} & \textbf{1.51} {\scriptsize(1.11)} & \textbf{2.19} {\scriptsize(1.11)} & \textbf{4.46} {\scriptsize(1.36)} & \textbf{8.98} {\scriptsize(2.32)} \\
 & FP16 & \textbf{1.16} {\scriptsize(1.12)} & \textbf{1.33} {\scriptsize(1.12)} & \textbf{1.16} {\scriptsize(1.08)} & \textbf{1.33} {\scriptsize(1.12)} & \textbf{1.60} {\scriptsize(1.13)} & \textbf{2.20} {\scriptsize(1.10)} & \textbf{4.42} {\scriptsize(1.31)} & \textbf{8.68} {\scriptsize(2.26)} \\
 & FP32 & \textbf{1.12} {\scriptsize(1.10)} & \textbf{1.11} {\scriptsize(1.08)} & \textbf{1.28} {\scriptsize(1.08)} & \textbf{1.56} {\scriptsize(1.09)} & \textbf{2.52} {\scriptsize(1.03)} & \textbf{4.63} {\scriptsize(1.16)} & \textbf{9.26} {\scriptsize(1.52)} & \textbf{17.98} {\scriptsize(2.27)} \\
\midrule
\multirow{3}{*}{CPU} & BF16 & \textbf{2.45} {\scriptsize(4.19)} & \textbf{2.59} {\scriptsize(4.44)} & \textbf{2.86} {\scriptsize(3.43)} & \textbf{3.04} {\scriptsize(1.85)} & \textbf{2.42} {\scriptsize(2.76)} & \textbf{5.35} {\scriptsize(4.07)} & \textbf{8.05} {\scriptsize(7.53)} & \textbf{45.29} {\scriptsize(8.17)} \\
 & FP16 & \textbf{2.88} {\scriptsize(4.79)} & \textbf{3.26} {\scriptsize(4.50)} & \textbf{4.75} {\scriptsize(3.52)} & \textbf{6.44} {\scriptsize(1.80)} & \textbf{11.04} {\scriptsize(2.42)} & \textbf{24.40} {\scriptsize(3.65)} & \textbf{64.42} {\scriptsize(5.71)} & \textbf{122.45} {\scriptsize(4.11)} \\
 & FP32 & 0.89 {\scriptsize(3.76)} & \textbf{1.10} {\scriptsize(2.83)} & \textbf{2.61} {\scriptsize(1.92)} & \textbf{5.54} {\scriptsize(1.14)} & \textbf{16.67} {\scriptsize(1.20)} & \textbf{36.79} {\scriptsize(1.96)} & \textbf{77.95} {\scriptsize(2.96)} & \textbf{231.01} {\scriptsize(3.64)} \\
\bottomrule
\end{tabular}%
}
\caption{Speedup of our $HDPx$ implementation over a dense \texttt{matmul} baseline. The memory-copy ratio is shown in parentheses. Speedups above 1 are bolded.}
\label{tab:benchmark-compact-speedup}
\end{table*}

\subsection{CUDA \& CPU Benchmarks}

We benchmark the runtime of signed permutation preconditioning with the fused kernel from Section~\ref{sec:fused-kernel}. We test both CUDA and CPU. We report speedup over a dense \verb|matmul| baseline. We also show the ratio to memory copy in parentheses as a reference. We test bf16, fp16, and fp32. The GPU is an NVIDIA RTX 3090. The CPU is an Intel Xeon w7-3465X workstation processor. We test Sylvester Hadamard sizes from 64 to 8192. Table~\ref{tab:benchmark-compact-speedup} shows the results.

\section{Conclusion}

We introduced Greedy Hadamard Alignment (GHA), a simple data-aware alternative to random sign flips before the Hadamard transform in LLM quantization. GHA builds a signed-permutation preconditioner from a pooled representative activation, combines a greedy flat-target search with an analytically optimal alignment step for any fixed target, and can be implemented with almost no extra inference overhead beyond a plain Hadamard transform. Unlike randomized Hadamard preprocessing, GHA uses calibration data to optimize the preconditioner for the target activations. Across tasks and models, this is enough to improve over randomized Hadamard baselines overall.

Our main empirical insight is that the value of a shared Hadamard preconditioner depends strongly on activation geometry. GHA works best when activations are directionally aligned and stable across calibration sources, which makes a shared representative vector more reliable. This explains why the gains are strongest in KV-cache quantization, especially for Keys, and more moderate and more calibration-dependent for hidden states. For hidden-state quantization, the gains are also more consistent on KL divergence than on perplexity, which suggests that GHA more reliably preserves the full output distribution than the single next-token probability. Cosine similarity and cross-source stability are therefore useful practical indicators of when shared preconditioning is likely to transfer.

\section*{Limitations}

Our study has several limitations. The best choice of representative vector among the mean, median, and extreme statistics is model dependent, and we do not yet have a principled way to predict which representative will work best for a new model. The rearrangement inequality gives an analytical solution only for the alignment step once the flat target $z$ is fixed. Searching for $z$ remains computationally expensive, especially in high dimensions. Our greedy search is heuristic and does not guarantee a global optimum of the surrogate objective, while restricting the search to a window may miss better candidates. Better algorithms for this step are still lacking. Finally, our evaluation primarily covers LLaMA and Qwen models under 2-bit KV-cache and W4A4KV4 hidden-state quantization. Broader validation across more architectures, bitwidths, tasks, and deployment settings is still needed.


\bibliography{custom}

\clearpage
\appendix

\section{Surrogate Objective}
\label{sec:appendix-surrogate-upper-bound}

\begin{figure}[t]
\centering
\includegraphics[width=0.9\linewidth]{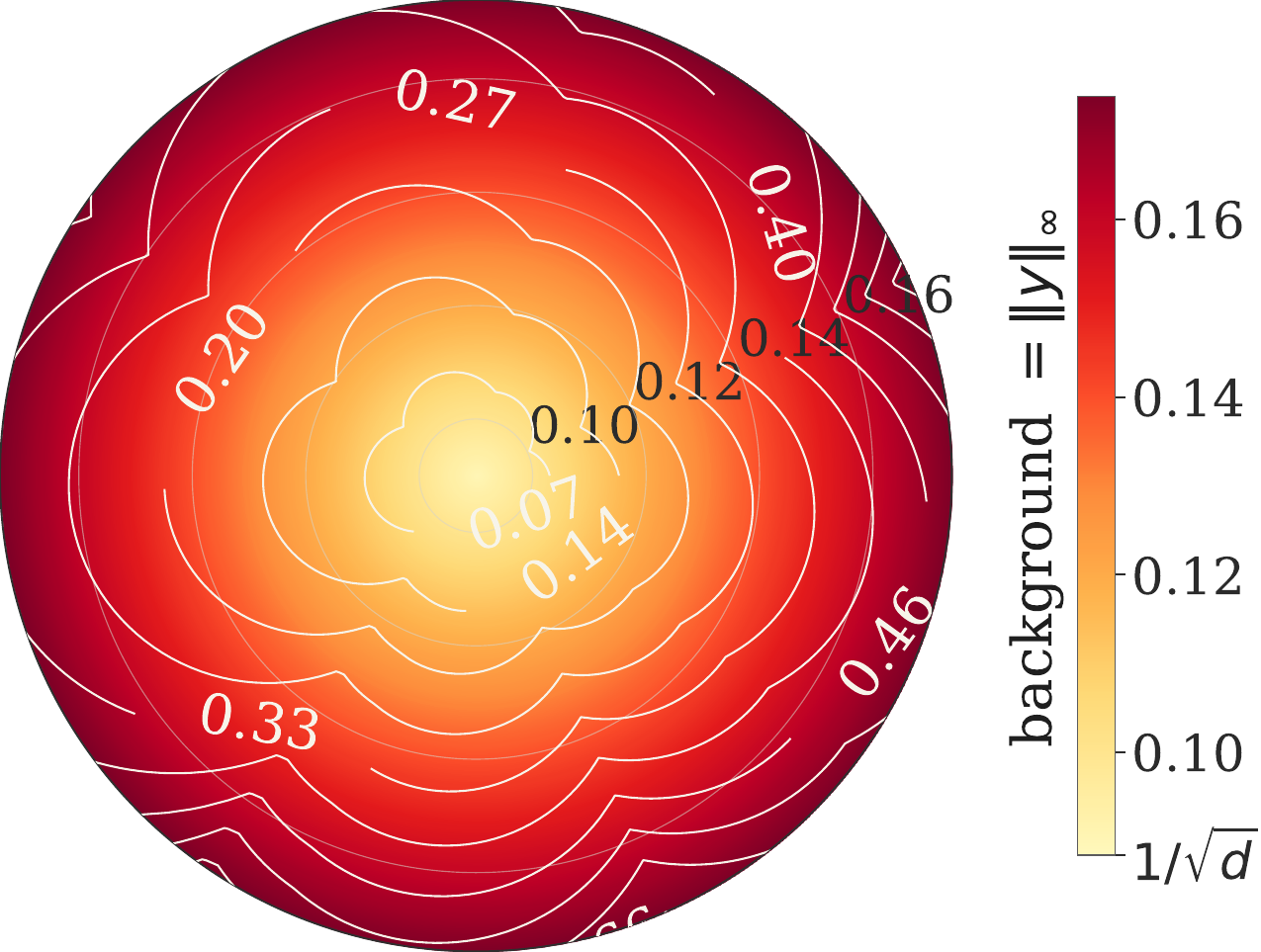}
\caption{Unit-sphere visualization of the flat-target surrogate. Contours show $\|y-z\|_2$, while the polar radius and background color show $\|y\|_\infty$.}
\label{fig:surrogate-upper-bound-contours}
\end{figure}

The analytical inequality in Section~\ref{sec:flat-target-surrogate} gives a valid upper bound on $\|y\|_\infty$, but the bound is not necessarily tight on real activations. Its main role in GHA is to provide a tractable surrogate objective for optimizing the flat target and the signed permutation. Figure~\ref{fig:surrogate-upper-bound-contours} visualizes this surrogate on the unit sphere with a fixed flat target $z \in \mathcal{F}_1$. The contour lines are level sets of $\|y-z\|_2$, while the polar radius and background color encode $\|y\|_\infty$. The figure illustrates that moving toward the flat target decreases both the surrogate distance and the transformed vector's $\ell_\infty$ value.

We further evaluate whether the optimized surrogate is useful in practice. We sample hidden states from LLaMA-2-7B on WikiText-2 and compare GHA with RHT across layers. For GHA, we report the actual peak $\|y\|_\infty$ and the analytical bound $\rho/\sqrt{d}+\|y-z^*\|_2$. For RHT, we report the mean and standard deviation of the actual peak. Table~\ref{tab:surrogate-empirical-effect} shows seven representative layers.

\begin{table}[t]
\centering
\resizebox{\linewidth}{!}{%
\begin{tabular}{@{}rrrr@{}}
\toprule
Layer & GHA actual $\|y\|_\infty$ & RHT mean $\|y\|_\infty$ & GHA bound \\
\midrule
0  & 0.00269 & $0.00779 \pm 0.000606$ & 0.0196 \\
5  & 0.0653  & $0.164 \pm 0.00961$    & 0.454 \\
10 & 0.105   & $0.305 \pm 0.0219$     & 0.651 \\
15 & 0.170   & $0.512 \pm 0.0416$     & 1.21 \\
20 & 0.336   & $1.07 \pm 0.0784$      & 1.09 \\
25 & 0.685   & $2.13 \pm 0.134$       & 2.23 \\
30 & 1.16    & $3.32 \pm 0.212$       & 4.81 \\
\bottomrule
\end{tabular}
}
\caption{Empirical effect of the surrogate on selected LLaMA-2-7B hidden-state layers. The GHA bound is valid but can be loose, while the optimized actual peak remains substantially below the RHT mean.}
\label{tab:surrogate-empirical-effect}
\end{table}

The bound is $3.2$--$7.3\times$ the measured GHA peak in these layers, confirming that it should not be viewed as a tight predictor. However, the optimized GHA peak is $2.5$--$3.2\times$ lower than the RHT mean and is below the RHT mean minus one standard deviation in every layer shown. Across all 32 layers, the optimized surrogate distance $\|y-z^*\|_2$ is strongly correlated with the actual peak $\|y\|_\infty$, as shown in Table~\ref{tab:surrogate-peak-correlation}.

\begin{table}[t]
\centering
\begin{tabular}{@{}lr@{}}
\toprule
Statistic & Value \\
\midrule
Pearson $r$ & 0.920 \\
Spearman $\rho$ & 0.935 \\
Pearson $r$ (log--log) & 0.949 \\
\bottomrule
\end{tabular}
\caption{Correlation between the optimized surrogate distance $\|y-z^*\|_2$ and the actual peak $\|y\|_\infty$ across all 32 LLaMA-2-7B hidden-state layers.}
\label{tab:surrogate-peak-correlation}
\end{table}

Together with the full-activation absmax and INT4 MSE results in Figure~\ref{fig:calib-shared-dp-more-layers}, these results show that the surrogate is an effective optimization target, without requiring it to be a tight bound or a global approximation to the original objective. The fixed-target alignment is exact for the surrogate, while the greedy target search remains heuristic.

\section{Efficient Computation of Off-Diagonal Cosine Similarity}
\label{sec:appendix-cosine-streaming}

One of the main reasons we choose off-diagonal cosine similarity as a metric to measure directional structure is that it can be computed exactly without forming the full pairwise cosine matrix. Given token activations $x_1, \ldots, x_T \in \mathbb{R}^D$, let
\begin{equation*}
\begin{aligned}
n_i = \frac{x_i}{\|x_i\|_2},
\qquad
\mathrm{cos}_{\mathrm{mean}} = \frac{\sum_{i \ne j} \langle n_i, n_j \rangle}{T(T-1)}.
\end{aligned}
\end{equation*}
If we define $s = \sum_{i=1}^T n_i$, then
\begin{equation*}
\|s\|_2^2
= \sum_{i,j} \langle n_i, n_j \rangle
= T + \sum_{i \ne j} \langle n_i, n_j \rangle,
\end{equation*}
because $\|n_i\|_2 = 1$ for every $i$. Therefore,
\begin{equation*}
\mathrm{cos}_{\mathrm{mean}} = \frac{\|s\|_2^2 - T}{T(T-1)}.
\end{equation*}

This identity turns the computation into a streaming reduction. We only need to normalize each activation, add it to $s$, and keep track of $T$. The final value then uses one $D$-dimensional dot product. The result is exact, uses $O(TD)$ total work and $O(D)$ memory, and avoids the $O(T^2)$ memory cost of explicitly forming the pairwise cosine matrix.

\section{Hidden-State Cosine Similarity Across Models}
\label{sec:appendix-hidden-cosine-all-models}

\begin{figure}[h]
\centering
\includegraphics[width=0.99\linewidth]{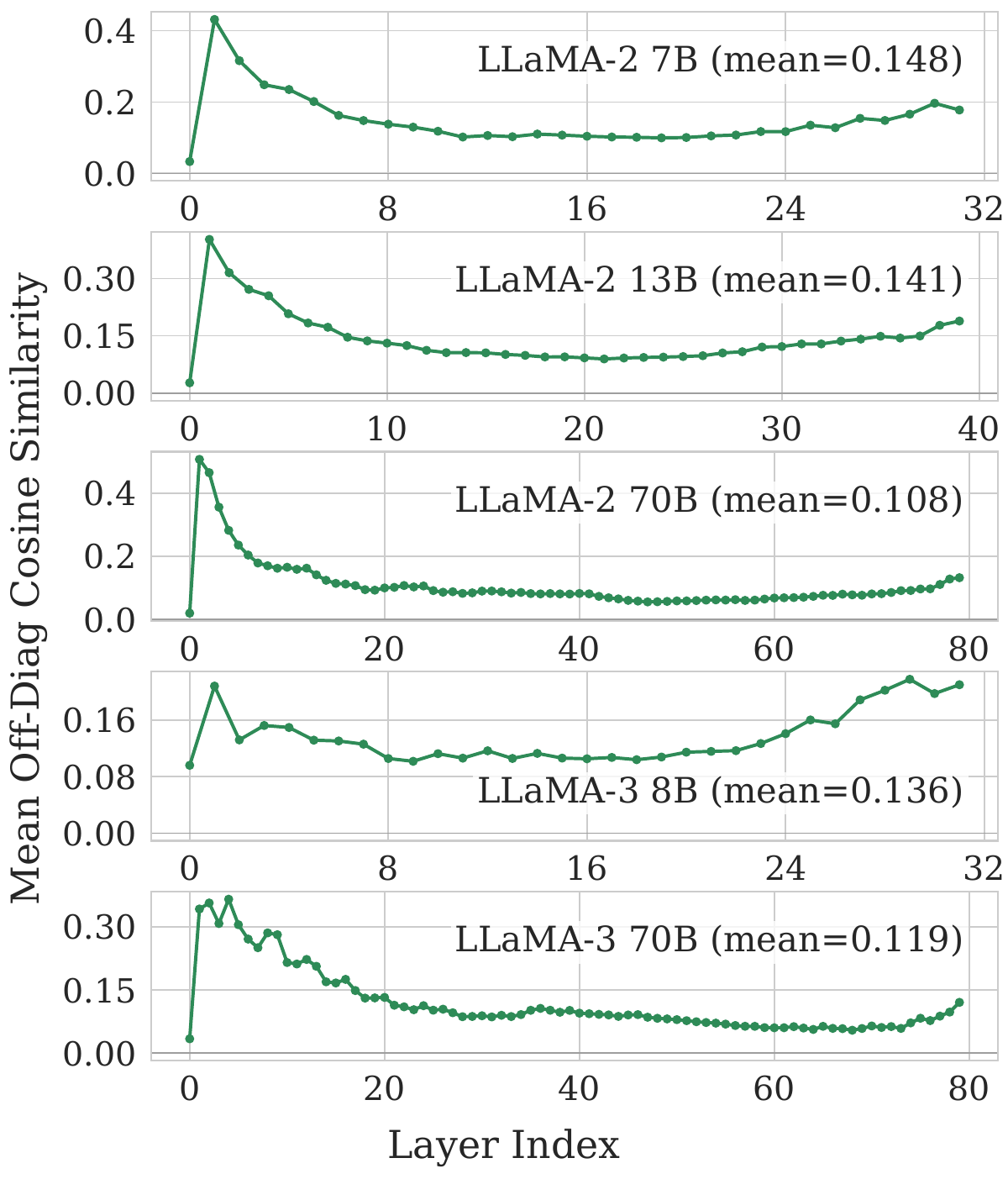}
\caption{Layer-wise mean pairwise cosine similarity of hidden states across five evaluated models. Each panel reports the mean off-diagonal cosine similarity over all token pairs at each layer.}
\label{fig:calib-cosine-similarity-hidden-all-models}
\end{figure}

Figure~\ref{fig:calib-cosine-similarity-hidden-all-models} extends the hidden-state cosine-similarity analysis from LLaMA-2 7B to all five evaluated model scales. Two patterns are consistent across models. First, the mean pairwise cosine similarity remains positive throughout the network, so the representative-vector approximation is still meaningful beyond a single model. Second, the larger 70B models have visibly lower average similarity than the 7B/8B/13B models, especially in deeper layers, which is consistent with the weaker and less stable hidden-state gains observed in Table~\ref{tab:hidden-language-modeling}. Among the smaller models, LLaMA-2 7B and 13B are broadly similar, while LLaMA-3 8B shows a flatter profile with a clearer rise in the final layers.

\begin{figure}[h]
\centering
\includegraphics[width=\linewidth]{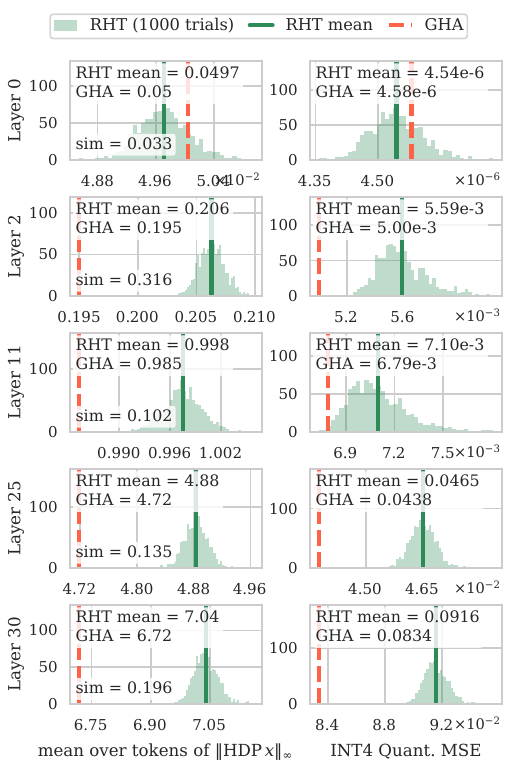}
\caption{GHA versus 1000 RHT trials across selected LLaMA-2 7B hidden-state layers. Left: mean-over-tokens $\|HDPx\|_\infty$. Right: per-token INT4 symmetric quantization MSE. Each row also reports the layer-wise mean cosine similarity.}
\label{fig:calib-shared-dp-more-layers}
\end{figure}

\section{Full-Activation Behavior Across Layers}
\label{sec:appendix-calib-shared-dp-more-layers}

As shown in Figure~\ref{fig:calib-shared-dp-more-layers}, GHA usually lies on the favorable side of the RHT trial distribution, but its separation on full token activations is smaller than on the calibration-derived representative. Optimizing one representative vector therefore captures useful structure without completely determining full-activation behavior.

The cosine-similarity annotations help explain why the size and stability of the gains vary by layer. Layers with larger hidden-state cosine similarity, such as the stronger-alignment early layer and the later layers where similarity rises again, tend to show clearer separation between GHA and the bulk of the RHT trials, especially on token-level absmax and often on quantization MSE as well. By contrast, layers with lower cosine similarity show much narrower gaps, which is consistent with the idea that a single representative vector becomes less reliable when token directions are less aligned.

\section{Comparison with SpinQuant}
\label{sec:appendix-spinquant-comparison}

\begin{table*}[t]
\centering
\scriptsize
\setlength{\tabcolsep}{2.5pt}
\resizebox{\linewidth}{!}{%
\begin{tabular}{llccccccccc}
\toprule
Model & Method & ARC-c & ARC-e & BoolQ & HellaS. & OBQA & PIQA & SIQA & WinoG. & Avg. \\
\midrule
\multirow{3}{*}{LLaMA-2 13B}
& RHT & 46.45$\pm$1.19 & 74.52$\pm$0.72 & \textbf{78.52$\pm$0.80} & 76.35$\pm$0.28 & 43.32$\pm$0.63 & 78.92$\pm$0.60 & 45.56$\pm$0.50 & 69.39$\pm$0.81 & 64.13$\pm$0.34 \\
& SpinQuant & \textbf{47.18} & \textbf{75.04} & 77.28 & \textbf{77.46} & 43.40 & \textbf{79.22} & 45.91 & 68.19 & 64.21 \\
& GHA & 46.42 & 74.24 & 78.23 & 76.71 & \textbf{44.20} & 78.78 & \textbf{46.67} & \textbf{71.03} & \textbf{64.54} \\
\midrule
\multirow{3}{*}{LLaMA-2 7B}
& RHT & 41.60$\pm$0.94 & 69.83$\pm$1.20 & \textbf{73.43$\pm$1.13} & 72.70$\pm$0.33 & 40.32$\pm$0.96 & 76.81$\pm$0.60 & 43.60$\pm$0.43 & 65.60$\pm$0.78 & 60.49$\pm$0.27 \\
& SpinQuant & \textbf{43.43} & \textbf{71.46} & 73.36 & 72.90 & 38.80 & 76.06 & 44.93 & 63.22 & 60.52 \\
& GHA & 40.87 & 70.29 & 73.06 & \textbf{73.20} & \textbf{41.40} & \textbf{76.99} & \textbf{44.98} & \textbf{66.93} & \textbf{60.96} \\
\midrule
\multirow{3}{*}{LLaMA-3 8B}
& RHT & 45.60$\pm$1.06 & 71.36$\pm$1.66 & 74.65$\pm$2.76 & 74.12$\pm$0.65 & 41.36$\pm$0.88 & 76.79$\pm$0.34 & 44.91$\pm$0.75 & 68.07$\pm$1.11 & 62.11$\pm$0.44 \\
& SpinQuant & \textbf{47.78} & 74.96 & 75.81 & \textbf{74.86} & 41.80 & 77.09 & 44.63 & 68.51 & 63.18 \\
& GHA & 47.35 & \textbf{75.04} & \textbf{76.64} & 74.59 & \textbf{42.40} & \textbf{77.37} & \textbf{45.19} & \textbf{69.93} & \textbf{63.56} \\
\bottomrule
\end{tabular}%
}
\caption{Zero-shot accuracy (\%) under W4A4KV4 quantization using the SpinQuant codebase. HellaS. and WinoG. denote HellaSwag and WinoGrande. Higher is better, and the best result for each model and task is bolded. RHT reports mean $\pm$ standard deviation over 10 seeds; SpinQuant and median-calibrated GHA are single runs.}
\label{tab:spinquant-zero-shot}
\end{table*}

This experiment is separate from the QuaRot-based evaluation in Section~\ref{sec:hidden-state-quantization}. We integrate GHA directly into the SpinQuant codebase and follow its W4A4KV4 pipeline on three smaller models.

\begin{table}[h]
\centering
\small
\setlength{\tabcolsep}{4pt}
\begin{tabular}{lccc}
\toprule
Model & RHT & SpinQuant & GHA \\
\midrule
LLaMA-2 13B & 5.38$\pm$0.01 & \textbf{5.24} & 5.35 \\
LLaMA-2 7B  & 6.13$\pm$0.02 & \textbf{5.94} & 6.04 \\
LLaMA-3 8B  & 7.86$\pm$0.05 & \textbf{7.35} & 7.75 \\
\bottomrule
\end{tabular}
\caption{WikiText-2 perplexity under W4A4KV4 quantization using the SpinQuant codebase. Lower is better, and the best result for each model is bolded. RHT reports mean $\pm$ standard deviation over 10 seeds; SpinQuant and median-calibrated GHA are single runs.}
\label{tab:spinquant-ppl}
\end{table}

SpinQuant achieves the best source-aligned perplexity for all three models, consistent with the greater expressiveness of its learned dense rotation. On zero-shot tasks, GHA has a small numerical advantage in average accuracy for all three models. However, SpinQuant and GHA are single-run results, so these differences do not establish statistical significance.

\begin{figure*}[!htbp]
\centering
\includegraphics[width=\linewidth]{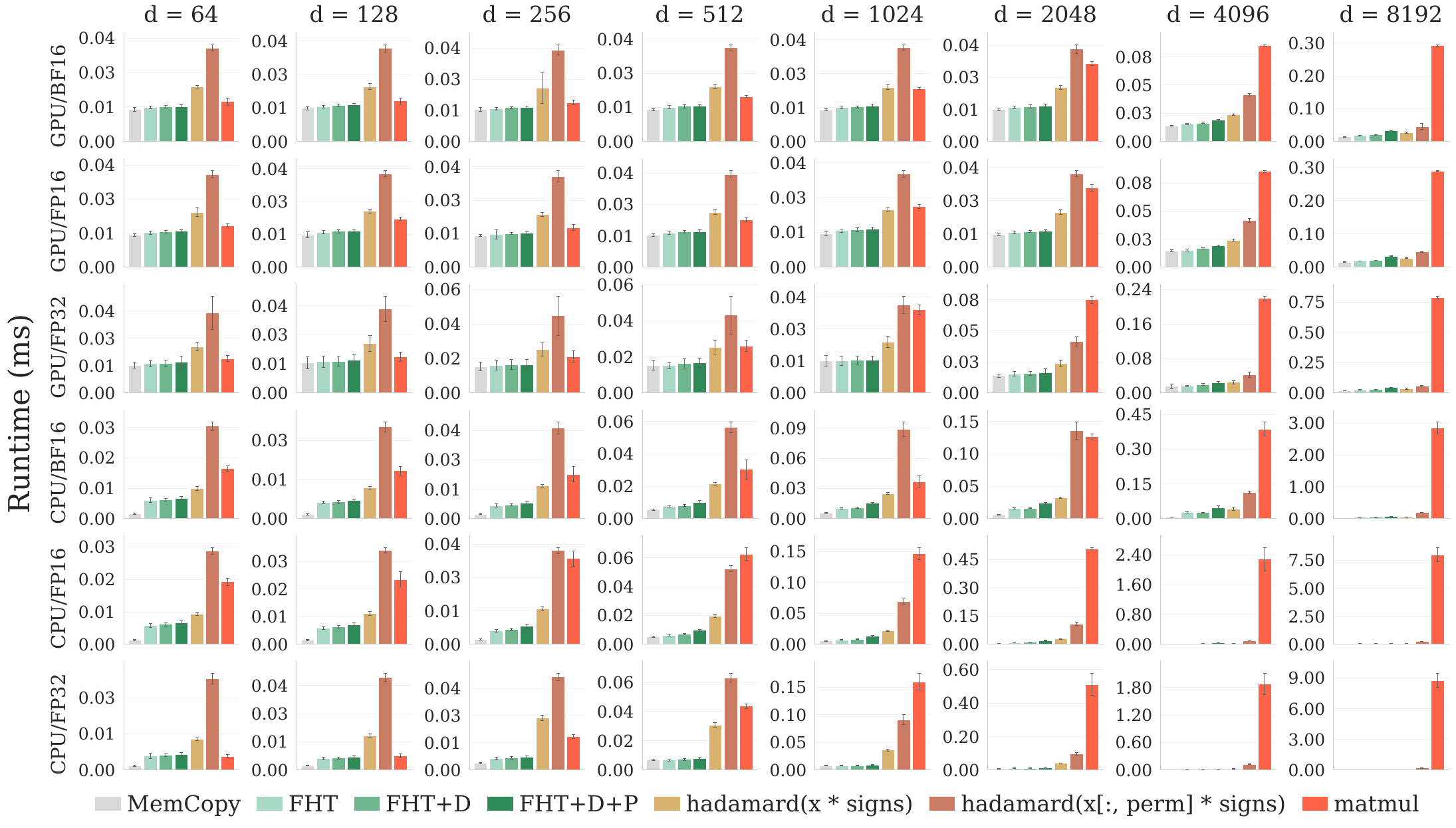}
\caption{Detailed GPU and CPU benchmark runtimes for all benchmarked implementations. Each row corresponds to one device and data type, and each column corresponds to one Hadamard dimension. Bars show mean runtime in milliseconds, with error bars denoting the standard deviation across repeated runs. The methods are \texttt{MemCopy}, \texttt{FHT}, \texttt{FHT+D}, \texttt{FHT+D+P}, \texttt{hadamard(x * signs)}, \texttt{hadamard(x[:, perm] * signs)}, and \texttt{matmul}.}
\label{fig:gpu-cpu-benchmark-details}
\end{figure*}

\section{Detailed CUDA and CPU Benchmark Breakdown}
\label{sec:appendix-benchmark-details}

Figure~\ref{fig:gpu-cpu-benchmark-details} provides the full per-method runtime breakdown underlying the compact comparison in Table~\ref{tab:benchmark-compact-speedup}.

The appendix figure makes two qualitative patterns explicit. First, the fused \texttt{FHT+D+P} implementation consistently improves over the unfused permutation/sign baselines, especially on CPU and at larger transform sizes where materializing the preprocessing steps is increasingly expensive. Second, the gap to the dense \texttt{matmul} baseline widens quickly with dimension, which complements the summarized speedup ratios in Table~\ref{tab:benchmark-compact-speedup}.

\begin{table*}[t]
\centering
\small
\setlength{\tabcolsep}{5pt}
\begin{tabular}{lcccc}
\toprule
Method & LLaMA-3.1 8B PH & LLaMA-3.1 8B PL & Qwen3 4B PH & Qwen3 4B PL \\
\midrule
GHA & \textbf{341s} (1.00$\times$) & \textbf{348s} (1.02$\times$) & \textbf{366s} (1.00$\times$) & \textbf{367s} (1.00$\times$) \\
DFRot & 1001s (2.94$\times$) & 5680s (16.66$\times$) & 527s (1.44$\times$) & 6350s (17.35$\times$) \\
ButterflyQuant & 4663s (13.67$\times$) & 1662s (4.87$\times$) & 5472s (14.95$\times$) & 1858s (5.08$\times$) \\
\bottomrule
\end{tabular}
\caption{End-to-end calibration time on an Intel Xeon Platinum 8592+ and one NVIDIA RTX 5880. Parentheses report runtime relative to GHA-PH for each model. Lower is better.}
\label{tab:calibration-cost}
\end{table*}

\section{End-to-End Calibration Cost}
\label{sec:appendix-calibration-cost}

GHA uses calibration data but is training-free and requires no gradient-based optimization. We compare its end-to-end calibration time with DFRot and ButterflyQuant on the RULER-4096 setup from Section~\ref{sec:experiments}. DFRot uses the official implementation with 100 iterations, while ButterflyQuant is reproduced with the paper's setting of 600 optimization steps.

Table~\ref{tab:calibration-cost} shows that GHA completes calibration in about six minutes for every setting. In contrast, DFRot and ButterflyQuant require $1.44$--$17.35\times$ the GHA-PH time. This substantial reduction in end-to-end calibration cost is a major practical advantage of GHA, especially because our implementation uses unoptimized Python.

\end{document}